\def\PREPRINT{}
\documentclass[runningheads]{llncs}

\usepackage[T1]{fontenc}
\usepackage{graphicx}
\usepackage{float}
\usepackage{booktabs}
\usepackage{tabularx}
\usepackage{xcolor}
\usepackage{hyperref}

\hypersetup{pdfborder={0 0 0}}

\ifdefined\PREPRINT
\usepackage{fontawesome5}
\usepackage{tikz}
\definecolor{cbblack}{RGB}{30,30,29}
\newcommand{\linkbutton}[3]{\href{#1}{\tikz[baseline=(b.base)]\node[fill=cbblack, text=white, rounded corners=4pt,
  inner xsep=8pt, inner ysep=4.5pt, font=\small\sffamily\bfseries](b){#2\hspace{0.45em}#3};}}
\fi

\newcommand{\runin}[1]{\par\smallskip\noindent\textbf{#1:}\ }

\begin{document}

\ifdefined\PREPRINT
\newsavebox{\cbmascotbox}
\sbox{\cbmascotbox}{\raisebox{-0.22\height}{\includegraphics[height=2.5em]{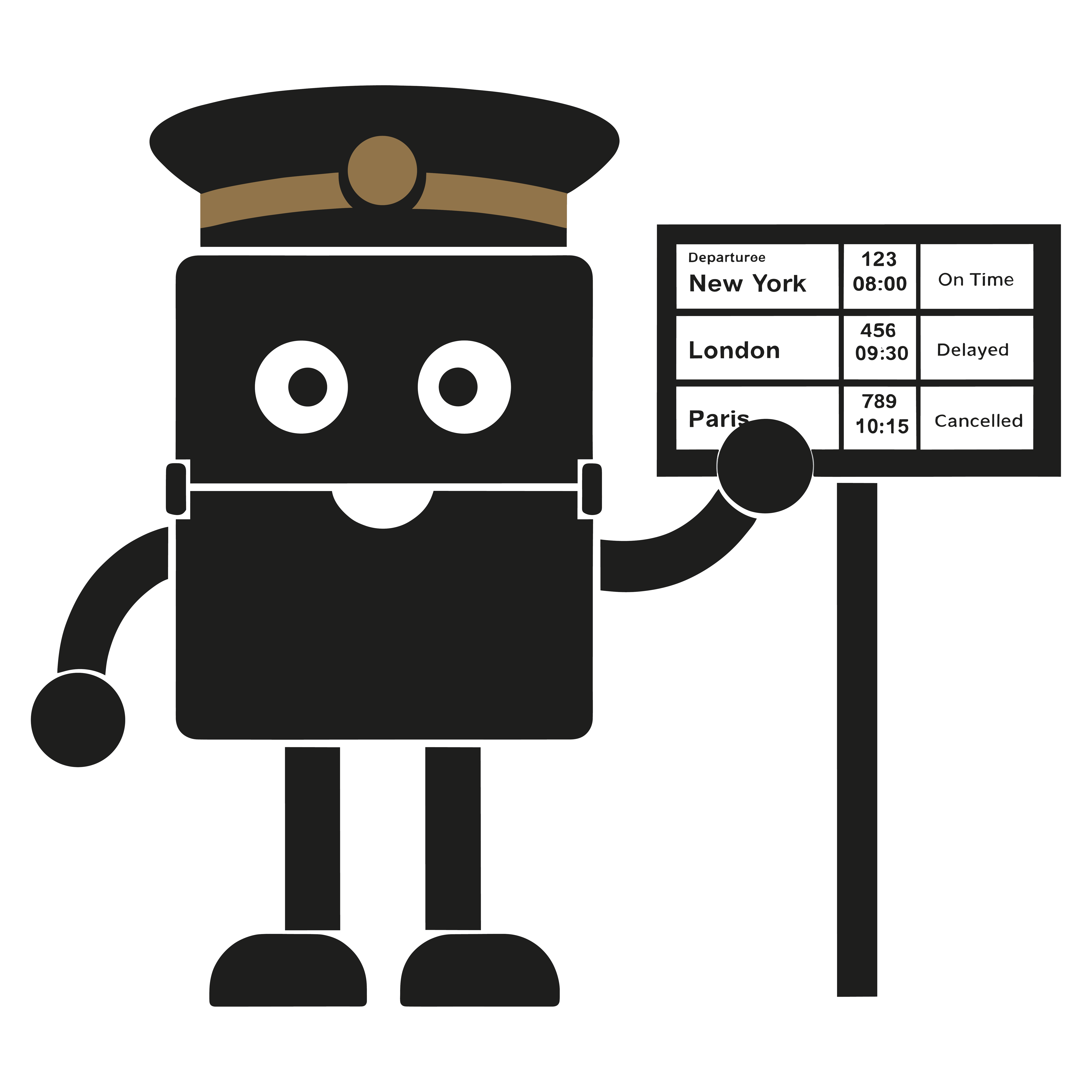}}}
\title{Callboard:\texorpdfstring{\hspace{0.4em}\protect\smash{\protect\usebox{\cbmascotbox}}\\}{ }Agent-Assisted Venue Recommendation, Publication Planning and Deadline Tracking}
\else
\title{Callboard: Agent-Assisted Venue Recommendation, Publication Planning and Deadline Tracking}
\fi
\titlerunning{Callboard: Venue Recommendation, Planning and Deadlines}
\author{Fabian~Lukassen\inst{1,2}\orcidID{0009-0003-5073-5574}\\
Christoph~Weisser\inst{2}\orcidID{0000-0003-0616-1027}}
\authorrunning{F. Lukassen and C. Weisser}
\institute{Georg-August-Universit\"at G\"ottingen, G\"ottingen, Germany\\
\email{fabian.lukassen@uni-goettingen.de}
\and
Hochschule Bielefeld (HSBI), Bielefeld, Germany\\
\email{christoph.weisser@hsbi.de}}

\maketitle
\ifdefined\PREPRINT
\vspace{-1.5em}
\begin{center}\small
\linkbutton{https://github.com/fabian-lu/callboard}{\faGithub}{Code}
\end{center}
\fi

\begin{abstract}
Researchers choose publication venues, plan fallback options and track submission deadlines by hand, often before the dates of the next edition are announced.
Callboard is an open-source web application that supports all three steps.
Researchers describe their work, upload a draft or paste a paper link, and see the journals and conferences where similar recent papers appeared.
For a specific manuscript, a project workspace estimates the probability of acceptance at each candidate outlet with a Bayesian credible interval.
The workspace compares venue reputation, deadlines and review duration, and builds sequential submission plans with an in-app agent that uses a large language model (LLM).
Researchers follow chosen venues on a personal board and receive upcoming conference deadlines in an iCalendar feed.
A shared catalogue stores each key date as confirmed or estimated.
A deterministic rule projects the next cycle of a conference, and an LLM agent in the background checks official pages and logs every change publicly.
The code is available under the MIT licence at \url{https://github.com/fabian-lu/callboard}.
\end{abstract}

\section{Introduction}

Choosing where to submit a paper is difficult, especially for early-career researchers who do not yet know the venues of their field.
Surveys of authors~\cite{Rowley2020FactorsInfluencing,Tenopir2016WhatMotivates,Nicholas2022ChoosingRight,Solomon2011PublicationFees} show that they balance scope and reputation against acceptance rates and review speed.
In computer science, authors also consider conferences, which serve as main outlets alongside journals~\cite{Freyne2010RelativeStatus,Franceschet2010RoleConference,Vrettas2015ConferencesVersus}.
Experienced researchers face a related planning problem.
A manuscript often fits several venues, and authors plan fallback options in case their first choice rejects the paper.
Conference deadlines are scattered across separate websites.
Moreover, the dates of the next edition are often still unannounced when authors plan a submission.

Existing tools address single parts of this workflow (Sect.~\ref{sec:related}).
Journal finders rank journals for an abstract, and community lists collect announced conference deadlines.
The OpenAlex database~\cite{Priem2022OpenalexFullyopen} indexes recent papers and their venues, yet it stores no upcoming submission dates.
None of these tools represents uncertainty about acceptance for a draft or connects venue choice with sequential fallback timelines.
Callboard combines venue discovery, publication planning for a draft and deadline tracking in one web application.
Our contributions are:
\begin{enumerate}
\item A web application, released as open source, with an in-app assistant driven by a large language model (LLM). Acting within the user's session, it recommends venues from open scholarly metadata and cites similar recent papers. Followed venues feed a personal deadline board and an iCalendar subscription.
\item A workspace for individual manuscripts that estimates the probability of acceptance at each candidate venue with a Bayesian credible interval. It compares acceptance against reputation and review duration, and builds sequential submission plans with fallback outlets.
\item A curation design for a shared catalogue of venue dates that projects unannounced cycles as marked estimates and delegates web checks to Hermes\footnote{\url{https://github.com/NousResearch/hermes-agent}}, an open-source agent. A custom skill restricts Hermes to official pages and records every update in a public change log.
\end{enumerate}

The remainder of this paper is organised as follows.
Section~\ref{sec:related} reviews related systems, and Sect.~\ref{sec:demo} gives an overview of Callboard's functionality from a user's perspective.
Interface screenshots for Sect.~\ref{sec:demo} are collected in Appendix~\ref{sec:appendix}.
Section~\ref{sec:system} then details the technical implementation, and Sect.~\ref{sec:conclusion} concludes with current limitations.

\section{Related Work}
\label{sec:related}

Journal finders suggest journals for a title or an abstract.
JANE~\cite{Schuemie2008Jane} covers biomedical journals, Elsevier Journal Finder~\cite{Kang2015ElsevierJournalFinder} the journals of its publisher, and B!SON~\cite{Entrup2023ComparingSearch} open-access journals.
Dehdarirad et al.~\cite{Dehdarirad2020ScholarlyPublication} review venue recommenders more broadly.
Deadline lists such as WikiCFP, AI Conference Deadlines and ccf-deadlines\footnote{\url{http://www.wikicfp.com}, \url{https://aideadlin.es}, \url{https://github.com/ccfddl/ccf-deadlines}} show the dates of conferences.
Users post these dates or add them through pull requests, and the lists show only dates that are already announced.
Event metadata is also curated in the OpenResearch wiki~\cite{Vahdati2016OpenresearchCollaborative,Fathalla2019ScientificEvents,Lackner2021AnalysingEvolution}, the EVENTSKG dataset~\cite{Fathalla2019Eventskg5star} and the ConfIDent platform~\cite{Hagemannwilholt2020ConfidentOpen}.
None of these tools suggests venues and also tracks their dates, and existing venue finders return point rankings without uncertainty intervals or fallback timelines.
Callboard covers journals and conferences, estimates dates that are not yet announced, estimates the chance of acceptance for a manuscript with explicit uncertainty, and keeps its catalogue current with an agent.

\section{Callboard in Use}
\label{sec:demo}

Callboard organises a researcher's workflow around three connected views: a personal deadline board for tracked outlets, a venue explorer backed by a shared catalogue, and dedicated workspaces for individual manuscripts.
An in-app assistant is available as a side drawer on every page.
Researchers can therefore carry out tasks either through direct controls or in natural language.
Appendix~\ref{sec:appendix} (Figs.~\ref{fig:welcome} to~\ref{fig:changes}) shows the main screens of the web interface.

\runin{Onboarding and research profile}
Researchers can sign in with an institutional account or start a temporary demonstration session that opens with a guided tour.
New users begin with a short conversational interview led by the assistant (Fig.~\ref{fig:welcome}).
The assistant asks about academic role, department, research topics, methods and upcoming manuscripts.
It also asks about publishing constraints, such as open-access mandates or preferences between fast review and venue prestige.
As the researcher answers, a live panel beside the chat records each item and proposes an initial set of journals and conferences to follow.

Everything that the assistant learns is saved in the editable research profile (Fig.~\ref{fig:profile}).
The profile stores a short summary, research fields, keywords, methods and career stage.
It also holds publishing preferences and durable personal notes, for example when open-access fees are unfunded in a project.
Researchers can link an ORCID iD~\cite{Laurel2012OrcidSystem}, Google Scholar, Semantic Scholar~\cite{Kinney2023SemanticScholar}, OpenAlex or a personal homepage, or search for their publication record by name.
When several scholars share a name, the assistant displays matching records with affiliations and sample papers for confirmation.
Once confirmed, it imports past publications to derive recurring topics and prior outlets.
The profile page also lets users choose among the language models offered by the deployment or connect a personal model endpoint and key.
Because the assistant reads this profile at the start of every conversation, later sessions begin with context without repeating basic questions.

\runin{Finding venues and the shared backlog}
After onboarding, a researcher can search for suitable outlets for new work at any time.
They can describe a topic in chat, upload a draft (PDF, Word, Markdown or LaTeX) or paste a link to a preprint or DOI.
For each candidate journal or conference, Callboard displays recent papers on similar topics that appeared there, with titles, years, citation counts and direct links as evidence of scope fit.
Each suggestion also lists citation indicators, open-access status and an initial estimate of acceptance chance, and indicates whether the venue is already curated.
Researchers can filter suggestions by outlet type (journal or conference) and open-access policy.

To keep daily views focused, the venue explorer defaults to showing only the outlets that the signed-in researcher follows.
Separate tabs expose the curated catalogue and a shared backlog of journals and conferences that surfaced across user searches and imported profiles.
Outlets in the backlog remain passive until someone chooses to follow one.
Following a backlog venue promotes it into active curation, and a background agent gathers missing descriptions, submission rules and upcoming dates.

\runin{Board, calendar feed and venue pages}
Followed outlets populate the personal board (Fig.~\ref{fig:board}).
The board orders upcoming milestones across followed conferences by the time left, covering abstract registration, full papers, rolling review and commitment deadlines.
Every deadline appears in its official conference zone, such as Anywhere on Earth (AoE), alongside the researcher's local time.
Each date also carries an explicit badge showing whether it is confirmed or estimated.
Researchers can assign priority levels and private notes to followed venues or hide outlets that they have ruled out.
The same schedule is available at a private calendar URL that adds automatic reminders in standard calendar clients.
Journals that accept submissions all year have no fixed annual deadline, so they stay on the board and in project workspaces without cluttering the calendar.

Clicking any outlet opens its dedicated venue page (Fig.~\ref{fig:venue}), which gathers the facts needed to judge suitability in one place.
The header summarises the venue's tier, broad area and next upcoming milestone with a live countdown.
Below, structured sections describe the venue's scope, explain how submission and peer review operate, and list representative recent papers.
A facts panel reports the typical acceptance rate, the expected duration of review and citation indices.
Beside it, a chronological list records past and upcoming editions with every milestone date and official link.

\begin{figure}[t]
\centering
\includegraphics[width=0.96\linewidth]{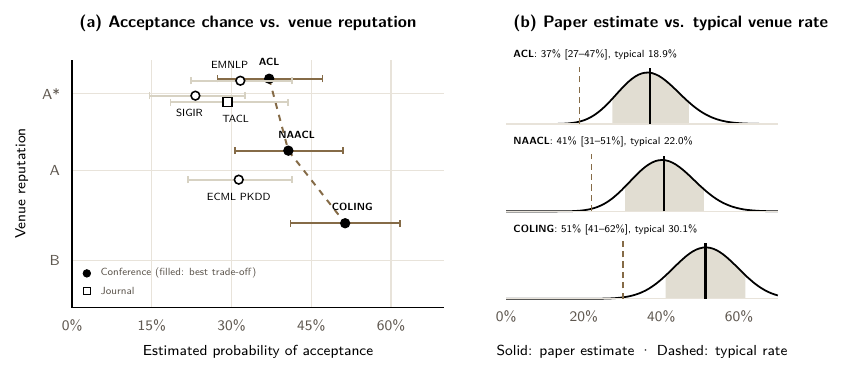}
\caption{Project workspace comparing estimated chance of acceptance and venue reputation for a manuscript.}
\label{fig:project}
\end{figure}

\runin{Paper workspaces}
General venue recommendations do not settle where a concrete draft should go, because manuscripts by the same author vary in maturity, empirical depth and fit to specific calls.
For an individual paper, the researcher opens a dedicated project workspace from an uploaded file, a pasted abstract or a preprint link (full screen in Fig.~\ref{fig:workspace}).
The workspace keeps a shortlist of candidate journals and conferences discovered from similar literature or added by hand.
At the top, a trade-off map plots the estimated probability of acceptance on the horizontal axis against venue reputation on the vertical axis (Fig.~\ref{fig:project}a).
Horizontal bars around each marker show the uncertainty range of the estimate.
Outlets without published acceptance statistics carry wider uncertainty bars than well-documented conferences.
Filled markers highlight the candidates that offer the strongest combinations of reputation and acceptance chance.

Selecting any candidate opens a side card and a table row that compare the paper-specific probability curve against the venue's typical acceptance rate (Fig.~\ref{fig:project}b).
Alongside the curve, the table lists matched similar papers, the next submission deadline and the expected duration of review.
Researchers mark the stage of their manuscript (early idea, working draft or submission-ready) and rate four aspects of the work: rigour, novelty, empirical depth and clarity.
Adjusting the stage or any rating updates the acceptance curves and uncertainty bars immediately, showing how stronger experiments or clearer presentation shift realistic target outlets.

\runin{Interactive publication advising}
Within a project workspace, researchers set personal priority weights across three competing goals: venue reputation, chance of acceptance and speed to decision.
Opening the assistant inside the workspace gives it full access to the manuscript text, candidate shortlist, deadlines and review durations.
On request, the assistant critiques the draft across the four readiness ratings, scores topical fit for individual venues and labels outlets as ambitious, target or fallback options (Fig.~\ref{fig:workspace}).
Because selective conferences reject most submissions, the workspace also builds two-step submission plans.
Each plan pairs an initial dated conference submission with a fallback after the expected notification date.
The fallback is either a journal with continuous submissions or a later conference that leaves enough time to revise the manuscript.
For every plan, the workspace reports the combined chance of acceptance across both attempts and the total expected time to a decision.

\runin{Keeping dates current}
When a conference's last known deadline passes before the next call for papers appears, Callboard places marked estimated dates on the board and calendar.
Authors can therefore plan months ahead while seeing which dates are still provisional.
In the background, an agent checks followed venues for updates every three days by default, and researchers can adjust this interval in their settings.
As soon as an official website announces new dates, the agent replaces the estimates with confirmed dates.
Researchers can also trigger an immediate check from any venue page when they suspect a deadline extension.
During a chat, researchers can ask about page limits, special tracks or review rules that are not covered by bibliographic metadata.
The assistant then delegates the question to the background agent, which reads the official web pages and returns a cited summary to the conversation.
Every automated edit appears in a public change log with its timestamp, field diff, explanation and verified official link (Fig.~\ref{fig:changes}).
Once a date is confirmed, its calendar event drops the estimate label.

\section{How Callboard Works}
\label{sec:system}

\begin{figure}[H]
\centering
\includegraphics[width=0.96\linewidth]{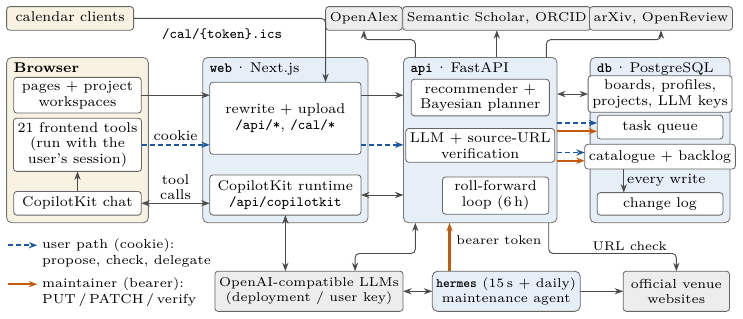}
\caption{Architecture of Callboard. Dashed arrows: tool calls of the assistant run in the browser with the user's session cookie. Thick solid arrows: Hermes writes with a bearer token that is limited to the catalogue and the task queue. Every catalogue write is recorded in the change log.}
\label{fig:architecture}
\end{figure}

\runin{Architecture}
Callboard runs as a single stack in Docker Compose (Fig.~\ref{fig:architecture}) with a web interface, an API on PostgreSQL and the open-source agent Hermes.
Both the assistant and Hermes call large language models (LLMs) through any OpenAI-compatible API.
Users can choose from models provided by the deployment or configure a personal endpoint and API key, which the server stores in masked form.
Administrators can switch the model and provider of Hermes live through an authenticated proxy on the API.
Anyone can read the catalogue and its change log, whereas writes require an administrator session or the maintainer token of Hermes.
Signed-in users can propose a venue, request a date check or submit a structured research question for Hermes.

\runin{Catalogue}
An edition of a venue holds key dates of eight kinds, such as abstract, paper and notification.
Two kinds serve ACL Rolling Review (ARR), a review process with several cycles per year: the submission to ARR and the later commitment of the reviewed paper to a conference.
Each key date has a time zone and a status, which is confirmed or estimated.
For conferences, the API derives the duration of review from the span between the submission date and the notification date of the edition.
For journals, a cited duration to first decision can be stored on the venue record.
The seed catalogue has 32 venues (18 conferences, 3 tracks and 11 journals) with 144 confirmed and 61 estimated dates.

\runin{Projection and curation}
Every 6 hours, the API projects the next edition of each annual conference or track that has no upcoming submission deadline.
Automatic projection can be disabled per venue for conferences that do not run every year.
It shifts every date of the latest edition by a whole number of weeks, so that the date keeps its weekday and lies as close as possible to the same calendar date one year later.
Projected dates are estimated and carry no source.

A review queue lists the upcoming editions of followed venues that are due for a check, which is the case when an edition was not checked within the shortest interval that its followers have set.
Hermes polls for user tasks every 15 seconds and works the 15 most urgent entries of this queue once a day.
It follows a skill, which is a procedure in natural language.
The skill instructs Hermes to confirm a date only from an official page that it has read, to state a source and a reason, and to delete nothing.
Every catalogue write appends its actor, diff, source and reason to the public change log.
The API limits the maintainer token to catalogue and task routes.
When Hermes marks a date as confirmed, the server fetches the cited URL, rejects known deadline aggregators, and checks that the submitted date appears in the page text.

\runin{Venue recommendation}
The recommender uses no embeddings and no LLM.
For each of 1 to 6 queries, the API retrieves the top 100 OpenAlex results for articles, conference papers and preprints from the past six years.
It groups these works by primary source.
A work at 0-based rank $r$, age $a$ in years and citation count $c$ adds the weight
\begin{equation}
w = \frac{1}{1 + r/15}\cdot\frac{1}{1 + 0.15\,a}\cdot\left(1 + \frac{\ln(1+c)}{3}\right).
\label{eq:weight}
\end{equation}
The raw score $S_v$ of a source $v$ is the sum of these weights.
Repositories such as arXiv are dropped unless no other source matches.
The 60 sources with the highest raw scores are linked to the catalogue by OpenAlex identifier, normalised name or acronym.
Sources outside the catalogue are excluded if their OpenAlex $h$-index is below 15.
The raw score is multiplied by a uniform quality prior $q = 0.25 + 0.75\,\min(1, \ln(1+h)/\ln 251)$, with no bonus for venues that are already in the catalogue.
Sources that do not yet match the catalogue are stored in a shared backlog without triggering the maintenance agent.
Once any user follows a backlog venue, the API promotes it and creates a research task for Hermes.
Profile preferences such as open access are not inputs of the score, but the assistant can filter by venue type and open access.

\runin{Bayesian acceptance model and sequential pathways}
For a manuscript $m$ and a venue $v$, Callboard models the probability of acceptance $\theta_{m,v}\in(0,1)$ with a prior $\mathrm{Beta}(\mu_0\kappa_0,(1-\mu_0)\kappa_0)$ of mean $\mu_0$ and concentration $\kappa_0$.
When the catalogue holds a published acceptance rate for $v$, $\mu_0$ equals that rate and $\kappa_0=20$.
Otherwise, $\mu_0$ uses a base rate for the tier ($\kappa_0=10$) or a monotone function of the OpenAlex $h$-index ($\kappa_0=7$).
Missing acceptance statistics therefore yield wider prior intervals.
Evidence for the manuscript updates the mean on the logit scale, which preserves $\mu_0$ when evidence is neutral:
\begin{equation}
\mathrm{logit}(\mu) = \mathrm{logit}(\mu_0) + \gamma_{\mathrm{fit}}\,z_{\mathrm{fit}} + \gamma_{\mathrm{qual}}\,m_{\mathrm{stage}}\,z_{\mathrm{qual}},
\label{eq:bayes}
\end{equation}
with $\gamma_{\mathrm{fit}}=0.65$ and $\gamma_{\mathrm{qual}}=0.85$.
The term $z_{\mathrm{fit}}\in[-1,1]$ combines the normalised OpenAlex weight $1-\exp(-S_v/2.5)$ with an optional rating of scope fit from the assistant.
The quality term $z_{\mathrm{qual}}\in[-1,1]$ averages four rubric scores on $[1,5]$ for rigour, novelty, empirical depth and clarity, centred at $3.0$.
The factor $m_{\mathrm{stage}}\in\{0.5,0.8,1.0\}$ scales $z_{\mathrm{qual}}$ for an early idea, a draft or a finished manuscript.
The posterior concentration $\kappa = \kappa_0 + \Delta\kappa_{\mathrm{oa}} + \Delta\kappa_{\mathrm{scope}} + \Delta\kappa_{\mathrm{rubric}}$ increases with similar papers and completeness, and decreases when the rubric scores disagree.
Exact 80\% and 95\% credible intervals follow from $\mathrm{Beta}(\mu\kappa,(1-\mu)\kappa)$ through the regularised incomplete beta function.
The workspace also marks the Pareto frontier over reputation and mean acceptance probability.
For sequential plans $(v_1,v_2)$ in which $v_1$ notifies at least 14 days before $v_2$ closes, or in which $v_2$ is a rolling journal, the workspace reports the cumulative probability $1-(1-\mu_1)(1-\mu_2)$.

\runin{Assistant, profile import and calendar feed}
The assistant exposes 21 tools, including \texttt{find\_venues}, \texttt{read\_paper\_link}, \texttt{delegate\_to\_hermes} and \texttt{save\_paper\_project}.
These tools run in the browser and call the REST API with the user's session cookie, so the assistant has no privileges beyond the user's own account.
Profile import resolves author records across the ORCID registry, OpenAlex and Semantic Scholar.
Paper links fetch metadata or full text from arXiv, OpenReview and Crossref DOIs.
The prompt instructs the assistant to call \texttt{find\_venues} before it recommends venues, to report acceptance estimates with their 80\% credible intervals and to call estimated dates estimates.
The calendar feed is an iCalendar document served at a secret URL.
It exports conference dates as all-day events and submission deadlines as timed events with reminders 7 days and 1 day ahead.
Journals accept submissions all year, so they appear on the board and in project workspaces without calendar deadlines.
The assistant sends the profile, the chat messages and the text of an uploaded paper to the configured LLM provider.

\section{Conclusion and Limitations}
\label{sec:conclusion}

Callboard joins venue recommendation from open scholarly metadata with publication planning for individual drafts, a curated catalogue of dates and a personal calendar feed.
Researchers can compare candidate outlets by estimated probability of acceptance, uncertainty, reputation, deadlines and review duration.
They can also build sequential fallback plans with an in-app LLM assistant.
In the background, an open-source agent verifies upcoming conference dates on official websites and logs every catalogue change publicly.

Several limitations remain in the current system.
First, projected conference dates are rough calendar estimates until an official call for papers appears.
A researcher could still miss a deadline if an edition moves earlier than projected before the next background check runs.
Although the server verifies that each confirmed date appears on a live web page outside known aggregators, it cannot guarantee that a matched date refers to the intended track.
Second, rejected manuscripts are rarely public outside open-review platforms~\cite{Dycke2022YesyesyesProactive,Kuznetsov2024WhatCan}.
Consequently, the weights and concentrations of the Bayesian model are transparent heuristics for decision support, and do not represent calibrated probabilities of peer review.
Finally, venue discovery depends on OpenAlex, which contains occasional errors in source names and document types~\cite{Ngel2025OpenalexFeatures,Doan2026OpenalexFocus}.

\bibliographystyle{splncs04}
\bibliography{references}

\clearpage
\appendix
\section{Application Interface}
\label{sec:appendix}
\renewcommand{\thefigure}{A\arabic{figure}}
\setcounter{figure}{0}

\begin{figure}[H]
\centering
\includegraphics[width=0.92\linewidth,height=0.35\textheight,keepaspectratio]{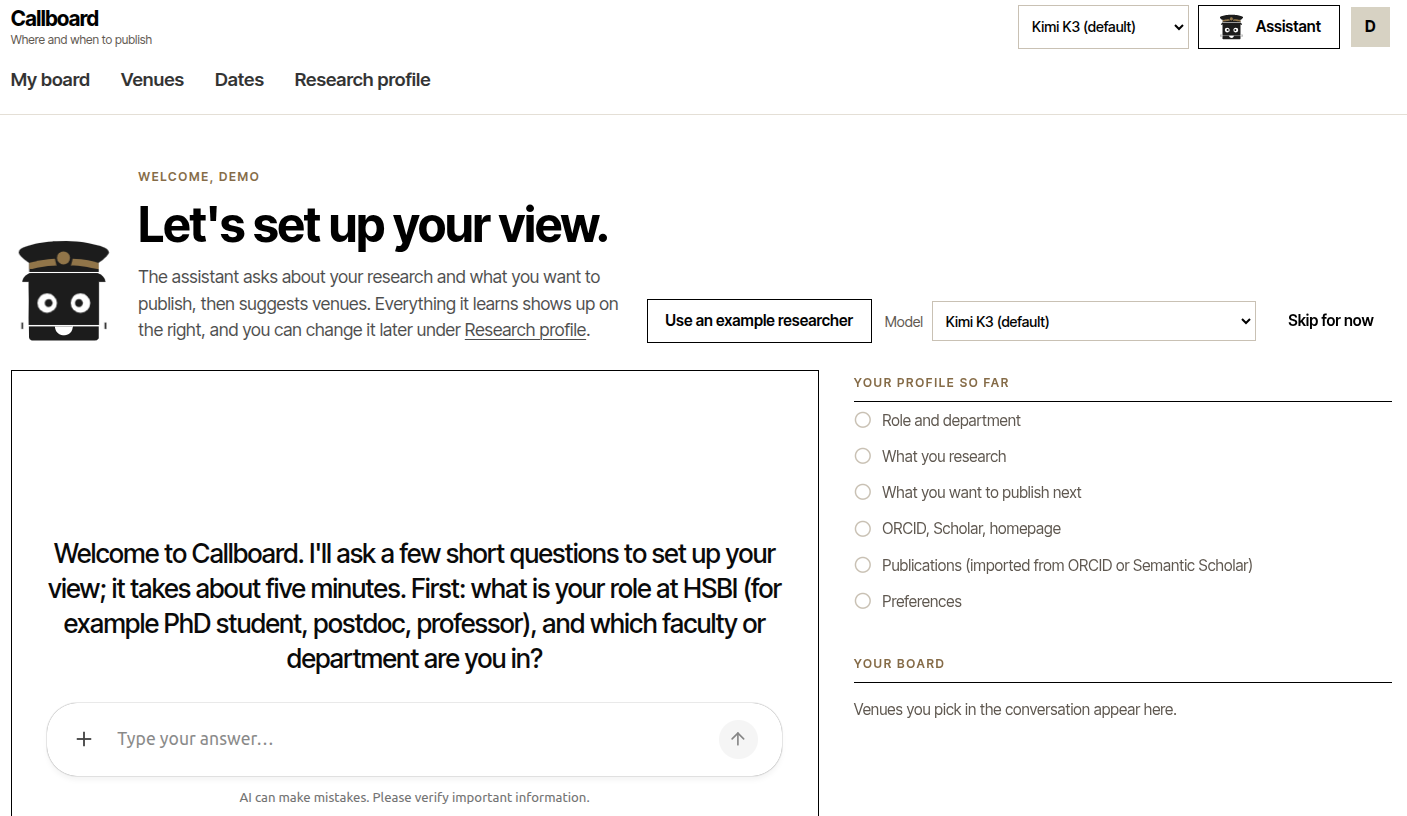}
\caption{Conversational welcome interview with live profile summary.}
\label{fig:welcome}
\end{figure}

\begin{figure}[H]
\centering
\includegraphics[width=0.80\linewidth,height=0.35\textheight,keepaspectratio]{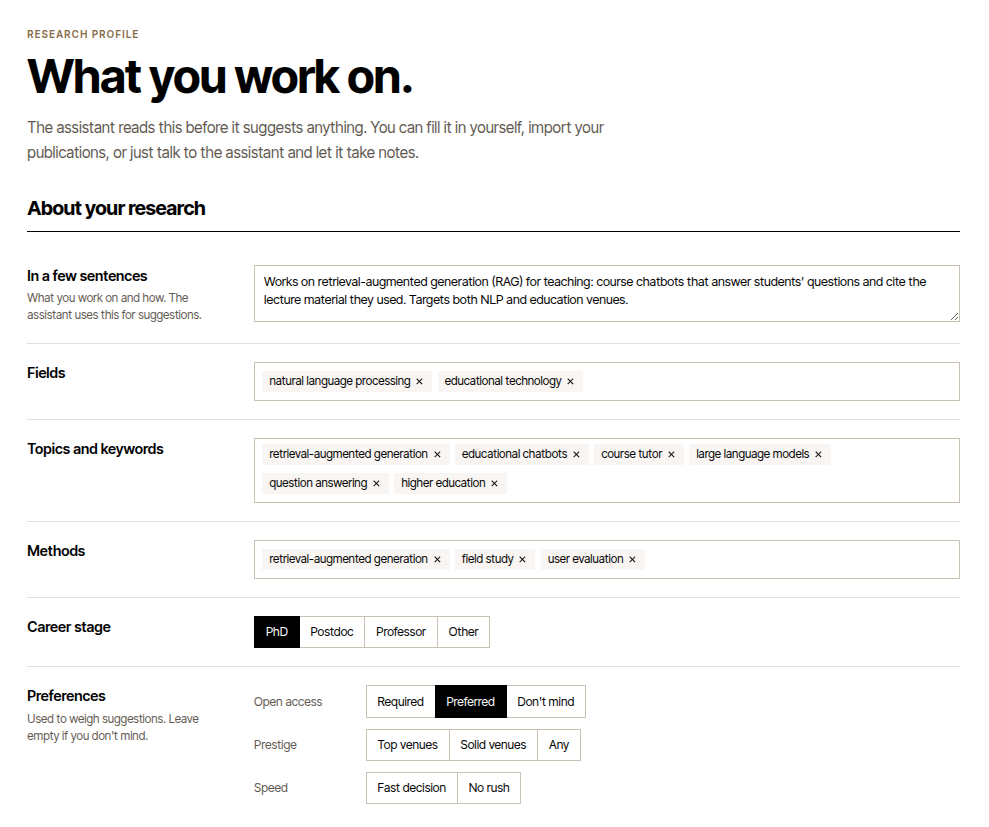}
\caption{Editable research profile storing topics, methods and publishing preferences.}
\label{fig:profile}
\end{figure}

\begin{figure}[H]
\centering
\includegraphics[width=0.92\linewidth,height=0.38\textheight,keepaspectratio]{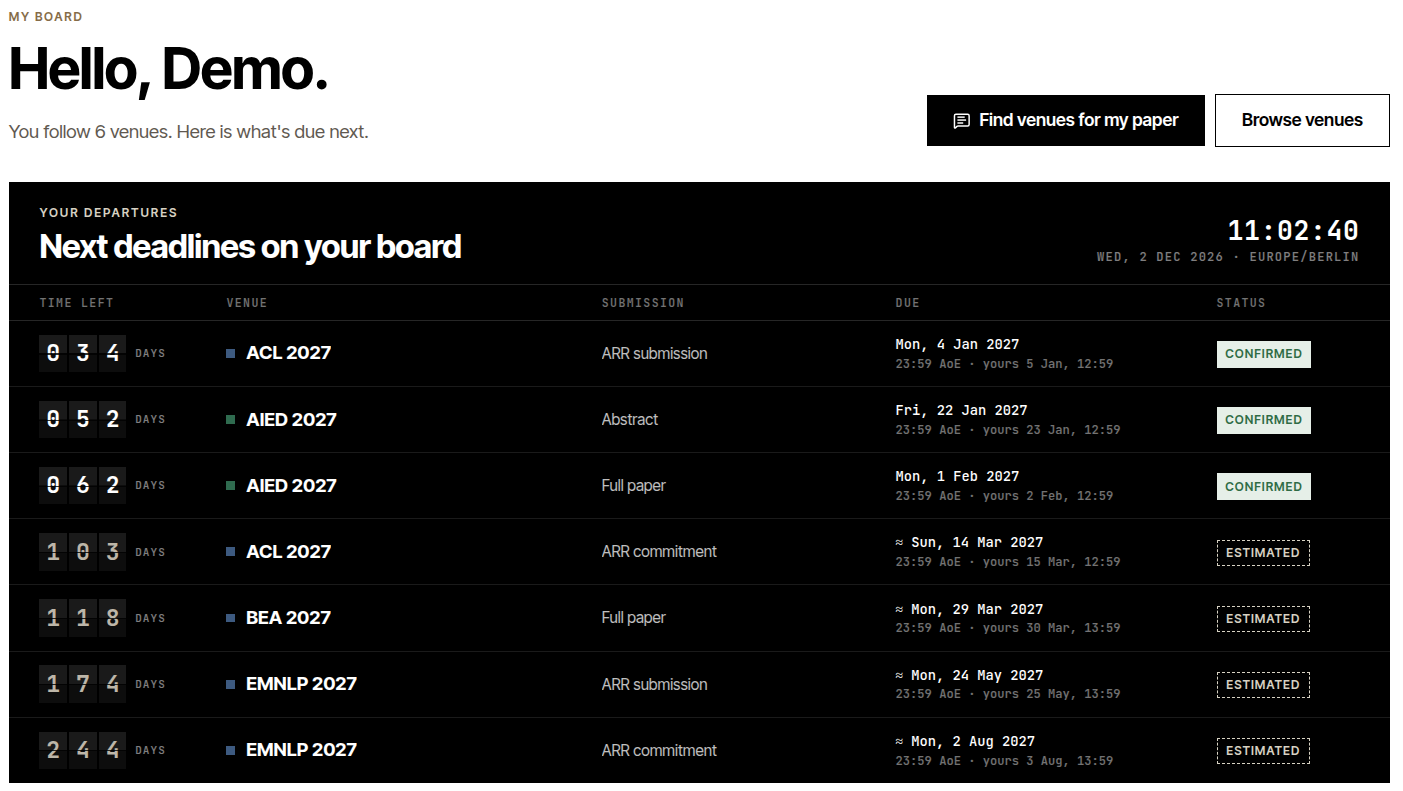}
\caption{Personal deadline board ordering upcoming milestones of followed venues.}
\label{fig:board}
\end{figure}

\begin{figure}[H]
\centering
\includegraphics[width=0.86\linewidth,height=0.43\textheight,keepaspectratio]{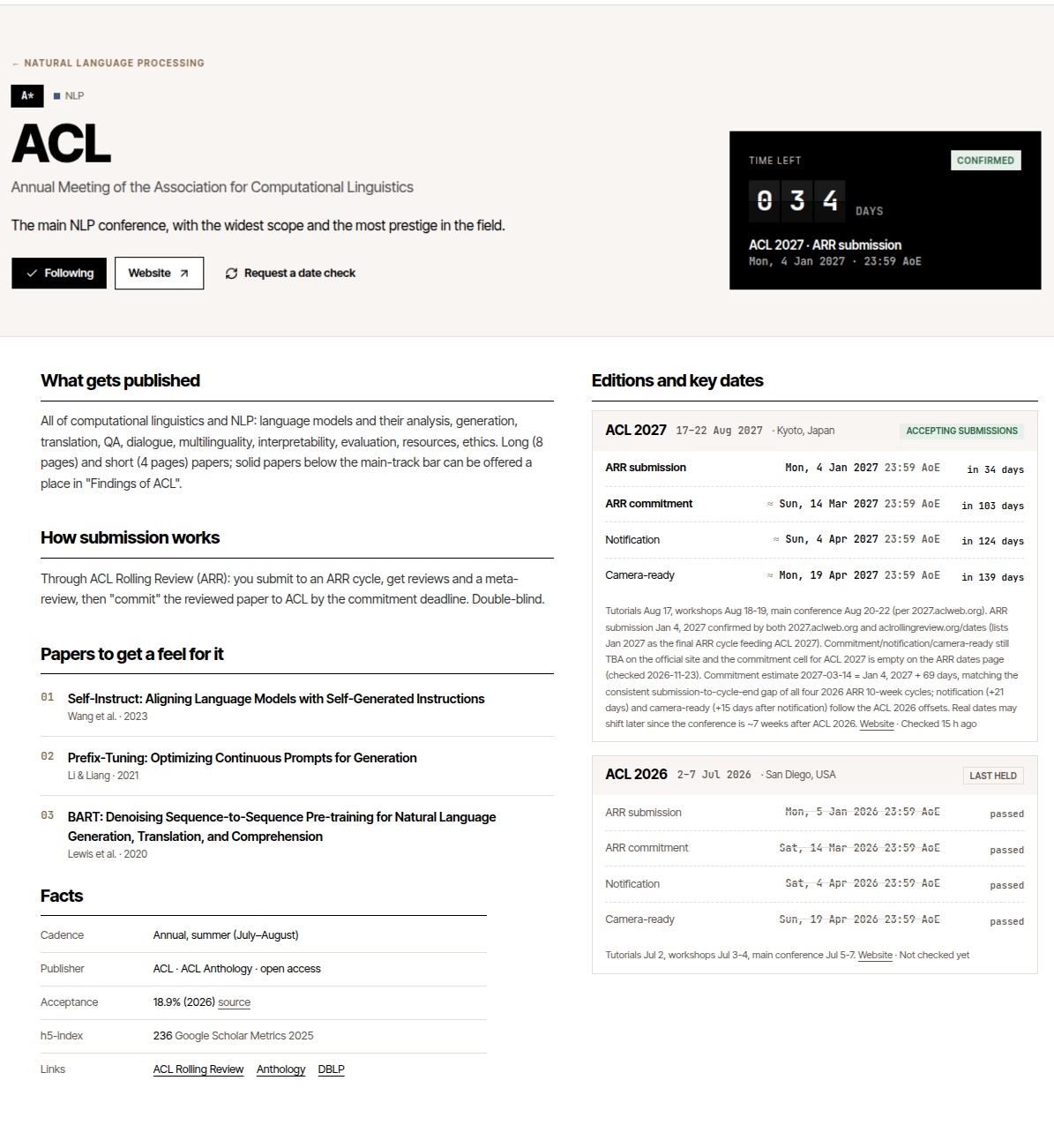}
\caption{Venue dossier page for ACL showing scope, review process, metrics and editions.}
\label{fig:venue}
\end{figure}

\begin{figure}[H]
\centering
\includegraphics[width=0.92\linewidth,height=0.45\textheight,keepaspectratio]{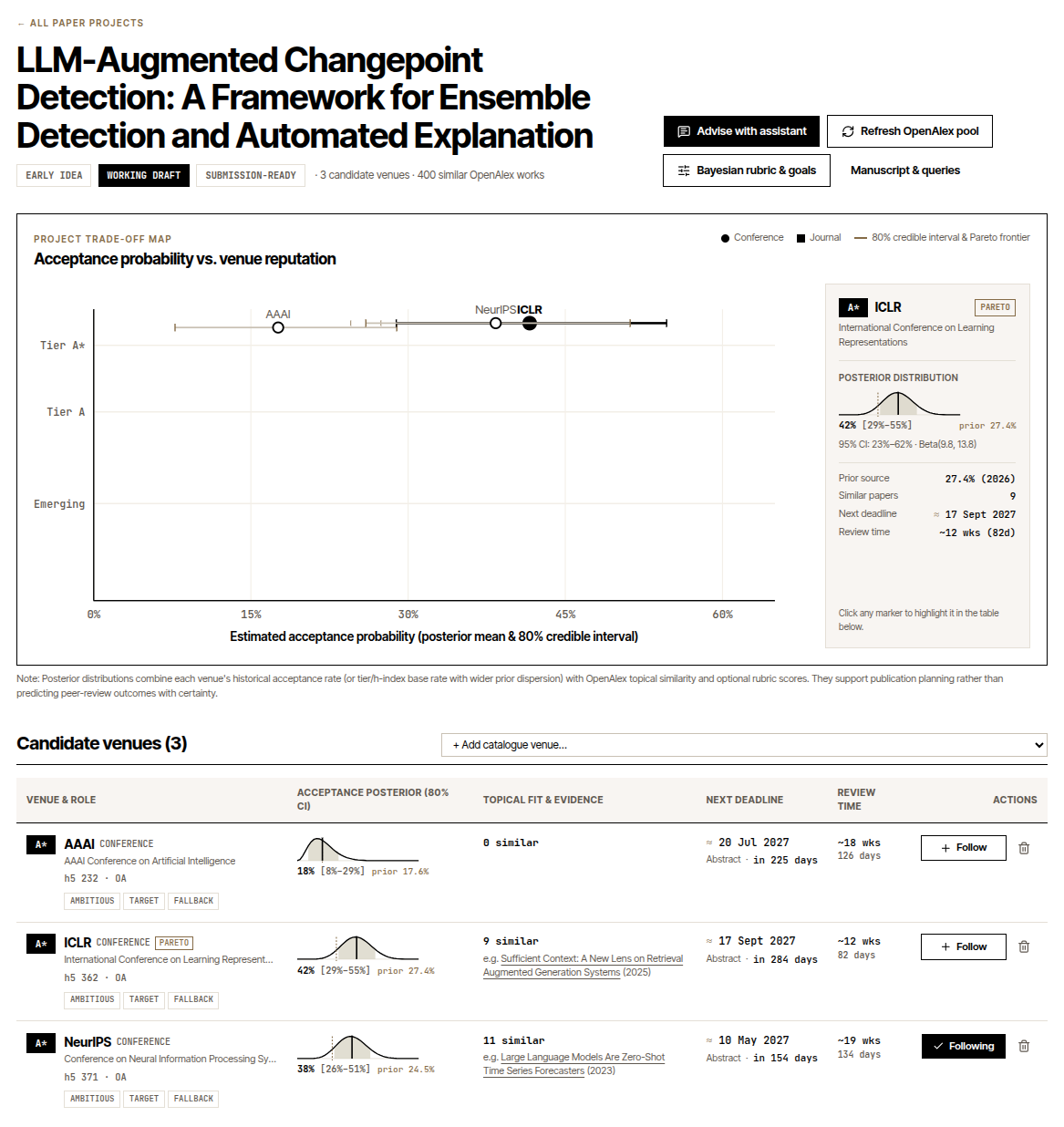}
\caption{Project workspace showing the trade-off map, candidate table, deadlines, review durations and role tags.}
\label{fig:workspace}
\end{figure}

\begin{figure}[H]
\centering
\includegraphics[width=0.90\linewidth,height=0.36\textheight,keepaspectratio]{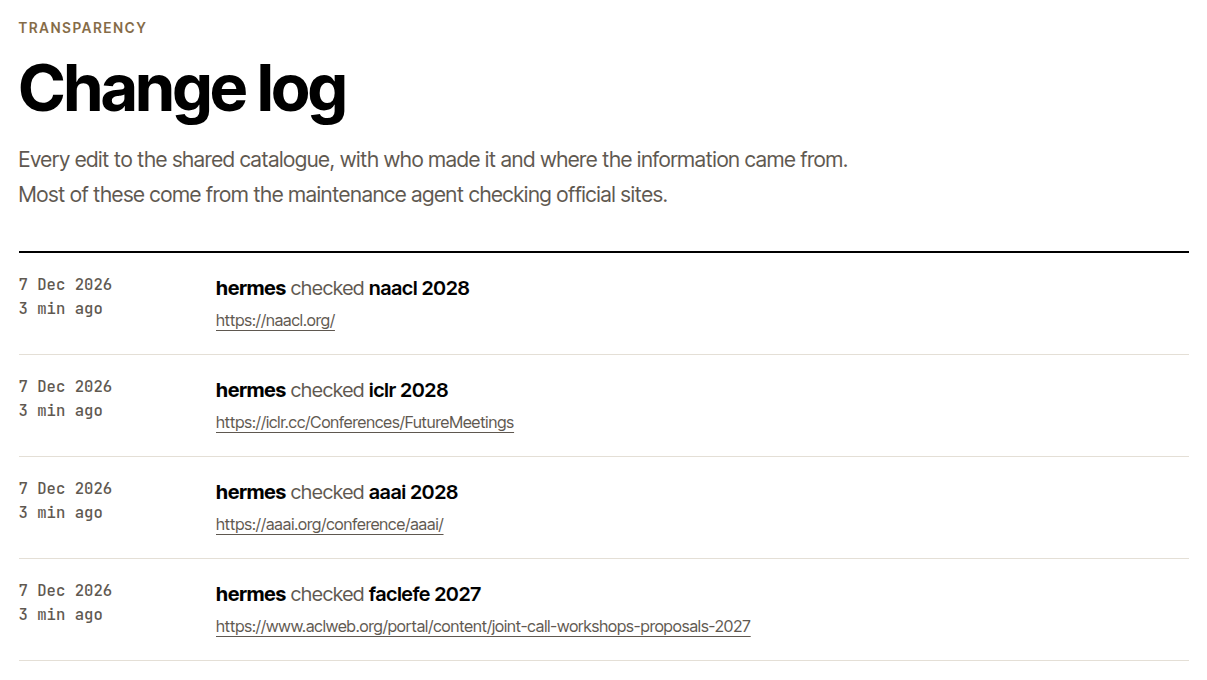}
\caption{Public change log recording catalogue checks and official source links.}
\label{fig:changes}
\end{figure}

Figures~\ref{fig:welcome} to~\ref{fig:changes} show the main views of the Callboard web interface discussed in Sect.~\ref{sec:demo}.

\end{document}